%% file: main.tex
\documentclass{article}
\input{preamble}
\newcommand{\arxivimplementation}{Code is available at \mbox{\url{https://github.com/Zijun-Xiong/LoST}}.}
\title{LoST: Localized Sparse Fine-Tuning for Large-Scale Pre-Trained Models}
\author{
Zijun Xiong \and Xianchao Guan \And Zheng Zhang\thanks{Corresponding author.}\\
\affiliations
School of Computer Science and Technology, Harbin Institute of Technology (Shenzhen),\\
Shenzhen 518055, China\\
\emails
\{24s051053, guanxianchao\}@stu.hit.edu.cn, darrenzz219@gmail.com
}
\begin{document}
\maketitle
\input{body}

\bibliographystyle{named}
\bibliography{references}

\clearpage
\input{sections/appendix}

\end{document}

%% file: preamble.tex
\usepackage{ijcai27}
\usepackage{times}
\usepackage{url}
\usepackage[hidelinks]{hyperref}
\usepackage[utf8]{inputenc}
\usepackage[small]{caption}
\usepackage{graphicx}
\usepackage{amsmath,amsfonts}
\usepackage{booktabs,tabularx,multirow,arydshln}
\graphicspath{{figures/}}
\newif\ifstandalonesupplement

%% file: body.tex
\input{sections/abstract}
\input{sections/introduction}

\input{sections/related-work}
\input{sections/method}
\input{sections/experiments}

\input{sections/discussion-conclusion}

%% file: sections/abstract.tex
\begin{abstract}
Parameter-efficient fine-tuning (PEFT) provides a practical alternative to full fine-tuning (FFT) for adapting large-scale pre-trained models, yet existing low-rank and sparse paradigms face fundamental structural limitations: low-rank methods constrain updates to a restricted subspace, while contemporary sparse methods often rely on decentralized sparsity patterns that fail to ensure complete information propagation. To address these issues, we propose Localized Sparse Fine-Tuning (LoST), a deterministic and structurally guided framework that enhances expressivity and stability through two complementary components. At the intra-layer level, a Regularized Sparsity Pattern (RSP) guarantees that every input sub-vector contributes to all output dimensions through localized structured updates. At the inter-layer level, a Pattern Sliding Mechanism (PSM) systematically varies sparsity patterns across depth to enrich information pathways and improve representational flexibility.
Experiments across 21 tasks in four domains demonstrate that LoST consistently outperforms state-of-the-art low-rank and sparse baselines while maintaining strong parameter efficiency. Notably, LoST even surpasses FFT on several benchmarks, highlighting its effectiveness and robustness.
\ifdefined\arxivimplementation\arxivimplementation\fi
\end{abstract}

%% file: sections/introduction.tex
\section{Introduction}

Large-scale pre-trained models exhibit remarkable general-purpose capabilities, yet adapting them via full fine-tuning (FFT) imposes prohibitive computational and memory overheads by modifying all parameters \cite{achiam2023gpt,singh2024study}. To address this resource bottleneck, parameter-efficient fine-tuning (PEFT) has emerged as a standard paradigm, freezing the pre-trained backbone while updating only a minimal set of task-specific components \cite{han2024parameter,prottasha2025peft}.
PEFT significantly reduces training costs while preserving competitive performance, with its contemporary techniques largely converging into two dominant categories: low-rank adaptation (LoRA) and sparse fine-tuning.

\begin{figure*}[t]
\centering
\includegraphics[width=\linewidth]{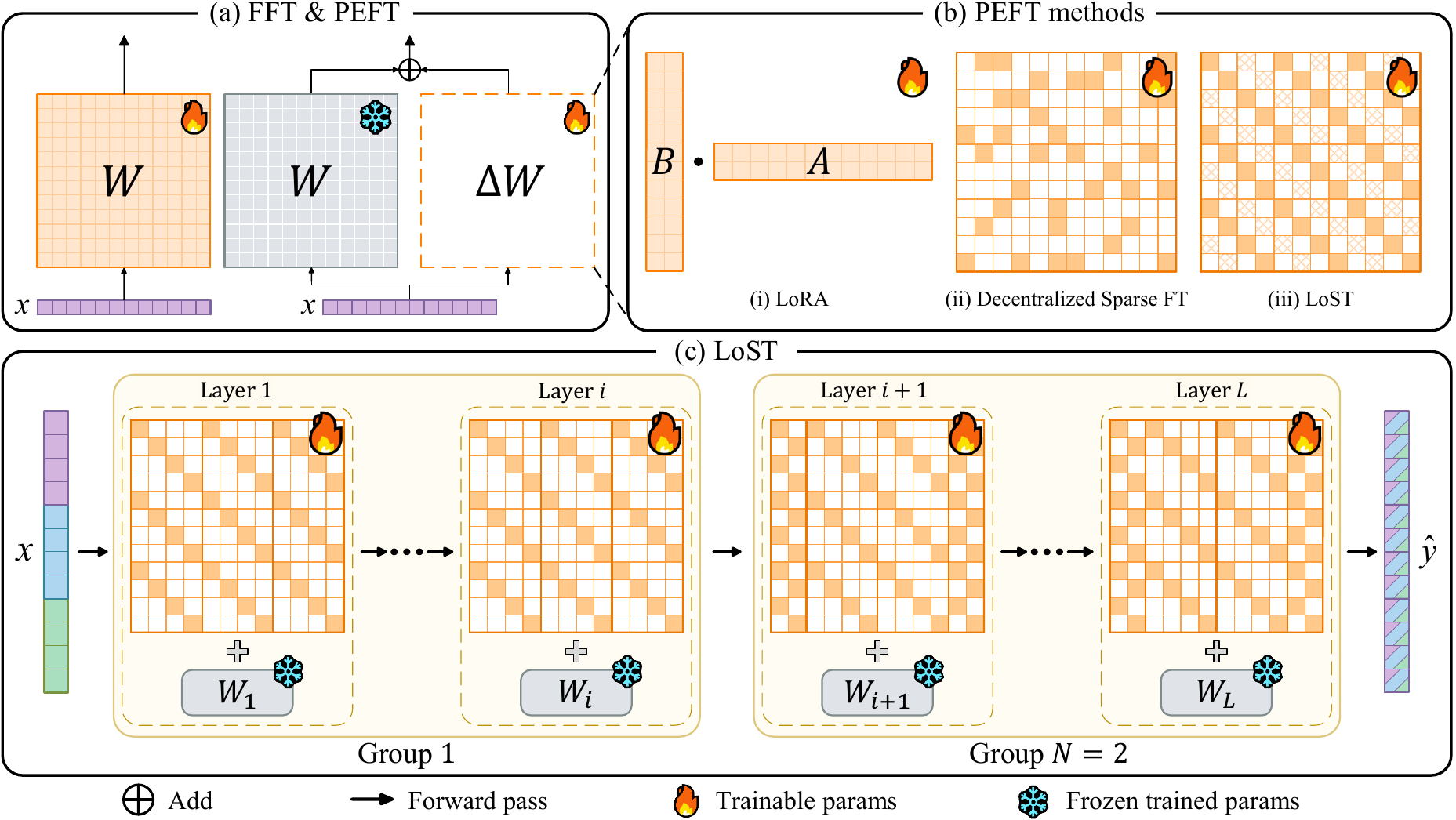}
\caption{
Overview of our LoST framework.
(a) Comparison between FFT and PEFT.
(b) Structural contrast of $\Delta W$.
(c) LoST integrates RSP for intra-layer information coverage and PSM for inter-layer pathway diversity.
}
\label{fig1}
\end{figure*}

LoRA and its variants are widely adopted for their structural stability and efficiency \cite{hu2022lora,liu2024dora,zhang2023adalora,meng2024pissa,wang2024lora}. As shown in Figure \ref{fig1}(b), LoRA injects trainable low-rank matrices to constrain updates within a subspace, significantly reducing training overhead \cite{mao2025survey}. However, this rigid constraint imposes an inherent expressivity bottleneck: limiting updates to a low-rank manifold hinders the modeling of high-dimensional feature variations, often leading to performance gaps relative to FFT on complex tasks \cite{zeng2023expressive,shuttleworth2024lora}.

As a complementary paradigm, sparse fine-tuning selects and updates a discrete subset of parameters while freezing the rest, typically relying on either data-driven saliency metrics or predefined patterns \cite{wang2025parameter,song2023sparse,frankle2018lottery}. Although these methods yield performance improvements, they often result in decentralized sparsity patterns where trainable elements are distributed irregularly without explicit structural constraints \cite{yang2024s}, as shown in Figure \ref{fig1}(b). From an information propagation perspective \cite{tanaka2020pruning,wang2020picking}, such irregularity fails to guarantee that all input features are adequately mapped to the output space, potentially causing incomplete information coverage and unstable adaptation.

To address these limitations and achieve both high representational capacity and structural stability, we propose Localized Sparse Fine-Tuning (LoST), which integrates the complementary strengths of low-rank and sparse paradigms by enforcing a deterministic and structured sparsity pattern that preserves the stability of constrained update spaces while enabling high expressivity. As illustrated in Figure \ref{fig1}(b), the framework allocates trainable parameters to predefined and localized positions within the weight matrix. This explicit structural organization provides consistent information coverage and facilitates more reliable and expressive \mbox{parameter-efficient adaptation}.

As depicted in Figure \ref{fig1}(c), LoST operates through two complementary components. At the intra-layer level, the Regularized Sparsity Pattern (RSP) employs uniform partitioning to allocate structured trainable blocks that guarantee every input sub-vector contributes to all output dimensions, thereby fundamentally eliminating the information degradation inherent in decentralized sparsity. At the inter-layer level, the Pattern Sliding Mechanism (PSM) systematically slides the sparsity pattern across layers, thereby constructing diverse information pathways throughout the network depth and substantially enhances representational flexibility. By reconciling the structural stability of low-rank adaptation with the high expressivity of sparse fine-tuning, LoST achieves robust adaptation with minimal parameter overhead. Extensive experiments show that LoST consistently outperforms existing low-rank and sparse baselines, remarkably surpassing \mbox{FFT on several benchmarks}.

%% file: sections/related-work.tex
\section{Related Work}

PEFT aims to adapt large pre-trained models by updating only a small subset of parameters while preserving most of the backbone weights. PEFT methods can be broadly grouped into low-rank adaptation and sparse fine-tuning.

\subsection{Low-Rank Adaptation}\label{sec:low-rank}
LoRA methods are based on the observation that the effective weight update $\Delta W$ of a pre-trained model lies in a low-dimensional subspace \cite{aghajanyan2020intrinsic}. Accordingly, LoRA constrains the update as the product of \mbox{two low-rank matrices}:
\begin{equation}
\Delta W_{\mathrm{LoRA}} = BA,
\label{eq:1}
\end{equation}
where $A \in \mathbb{R}^{r \times d_{\mathrm{in}}}, B \in \mathbb{R}^{d_{\mathrm{out}} \times r}$, and $r \ll \min(d_{\mathrm{in}}, d_{\mathrm{out}})$.

Numerous extensions have been proposed to improve flexibility and stability. AdaLoRA \cite{zhang2023adalora} dynamically allocates the rank budget across layers, while DoRA \cite{liu2024dora} separates magnitude and direction in weight updates for finer control. Other works, including PiSSA \cite{meng2024pissa} and MiLoRA \cite{wang2024milora}, leverage SVD-based initialization to stabilize training, and GOAT \cite{fan2025make} further combines SVD priors with a Mixture-of-Experts design to enhance robustness. LoFT \cite{tastan2026loft} calibrates optimizer moments as the low-rank subspace changes to approximate full fine-tuning.

Despite these advances, the fixed rank-$r$ constraint imposes an expressivity bottleneck, limiting the model's ability to capture complex high-dimensional dependencies \cite{zeng2023expressive,li2024lorasc}.
In contrast, LoST circumvents this restriction through deterministic localized sparsity, which constructs structurally high-rank updates to enhance representational capacity without relying on \mbox{low-dimensional projections}.

\subsection{Sparse Fine-Tuning}
A distinct PEFT paradigm is sparse fine-tuning, which selectively updates a parameter subset while keeping the remainder frozen. The incremental weight matrix is formulated as:

\begin{equation}
\Delta W_{\mathrm{Sparse}} = \mathcal{M} \odot \mathbf{S},
\label{eq2}
\end{equation}
where $\mathcal{M} \in \{0,1\}^{d_{\mathrm{out}} \times d_{\mathrm{in}}}$ is a binary mask indicating trainable locations, $\mathbf{S} \in \mathbb{R}^{d_{\mathrm{out}} \times d_{\mathrm{in}}}$ contains the corresponding update values, and $\odot$ denotes element-wise multiplication.

Existing sparse methods mainly differ in their mask construction strategies. Many approaches derive masks from salience metrics computed during a warm-up phase. For example, SMT \cite{he2025smt}, SIFT \cite{song2023sparse}, and Fisher Mask \cite{sung2021training} rely on gradient or Fisher information, while SpIEL \cite{ansell2024scaling} and SPEFT \cite{liu-etal-2025-refining} leverage momentum statistics or systematic metric evaluations. Alternatively, predefined-pattern methods such as SpaRTA \cite{rios2025sparsity}, SHiRA \cite{bhardwaj2024sparse}, and S$^2$FT \cite{yang2024s} avoid saliency estimation via random or fixed structural rules. DiaBlo \cite{gurses2026diablo} updates dense diagonal blocks, while SWIFT \cite{guan2026breaking} mixes features within blocks and permutes their outputs across groups.

Crucially, most of these sparse approaches yield decentralized masks $\mathcal{M}$ with irregular non-zero distributions. This decentralized sparsity provides no assurance that all input features adequately contribute to the output space, potentially limiting model expressivity.
LoST resolves this issue by enforcing a regularized and interpretable sparsity pattern: updates are restricted to deterministic localized positions, structurally ensuring complete information propagation and mitigating the degradation associated with decentralized sparsity.

%% file: sections/method.tex
\section{Method}\label{sec3}

As illustrated in Figure \ref{fig1}(c), while keeping pre-trained weights frozen, LoST explicitly prescribes the spatial distribution of non-zero entries within the incremental matrix $\Delta W$, which establishes stable and interpretable parameter localization in the sparse update space via two complementary levels: an intra-layer RSP and an inter-layer PSM.

\subsection{Problem Analysis}\label{sec3.1}

From an information propagation perspective, decentralized sparsity patterns exhibit an inherent structural limitation. To formally characterize this issue, we analyze the propagation behavior through the lens of linear mappings.

\begin{figure}[t]
\centering
\includegraphics[width=\linewidth]{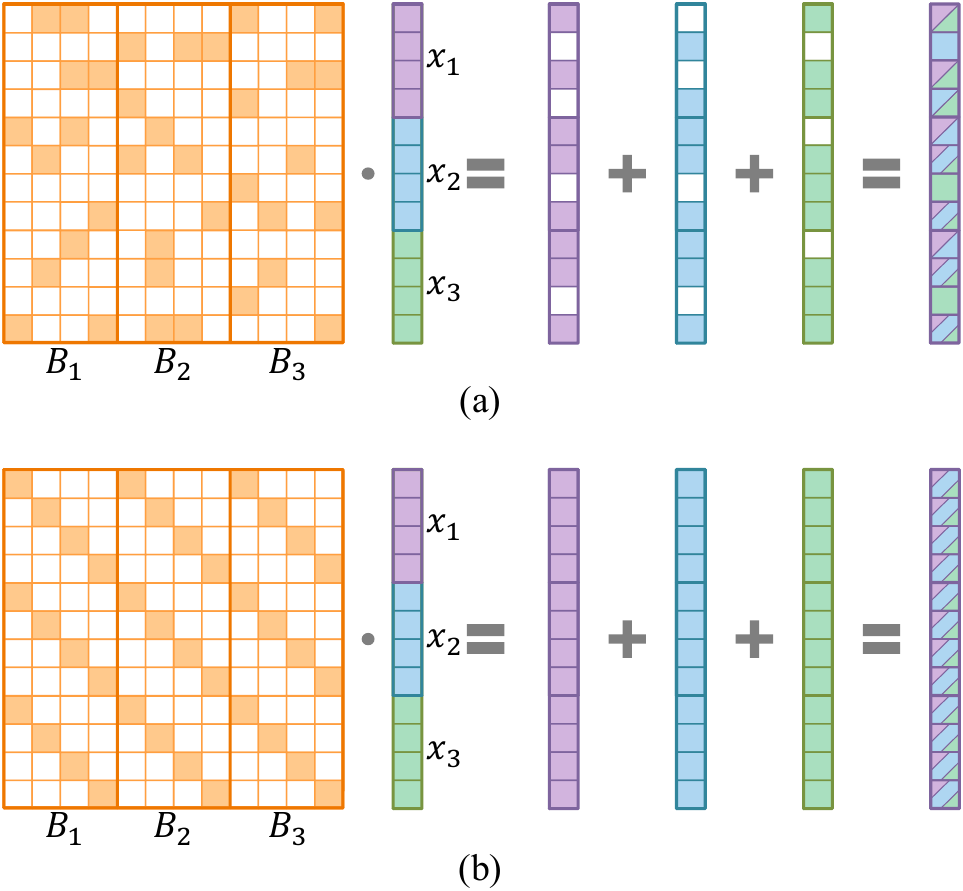}
\caption{(a) Decentralized sparsity leads to information degradation (missing colors in output). (b) Our RSP ensures that every output dimension receives information from all input sub-vectors.}
\label{fig2}
\end{figure}

Prior studies reveal that token embeddings in large language models implicitly cluster into latent factors capturing specific linguistic attributes \cite{karwa2025disentangling,MELLINAANDREU2025114507}. Since the precise boundaries of these semantic factors are typically unknown, we adopt uniform partitioning as a robust proxy to ensure comprehensive information coverage. Specifically, we partition the input vector $x \in \mathbb{R}^{d_{\mathrm{in}}}$ into $k$ contiguous sub-vectors, $x =[x_1, \dots, x_k]$. Correspondingly, the incremental weight matrix $\Delta W \in \mathbb{R}^{d_{\mathrm{out}} \times d_{\mathrm{in}}}$ is decomposed into submatrices $\Delta W =[B_1, \dots, B_k]$, where $B_i \in \mathbb{R}^{d_{\mathrm{out}} \times (d_{\mathrm{in}}/k)}$. The update can be written as:
\begin{equation}
\Delta W x = \sum_{i=1}^{k} B_i x_i.
\label{eq:3}
\end{equation}

For complete information propagation, every input sub-vector must contribute to all output dimensions, requiring that no submatrix $B_i$ contains all-zero rows. However, decentralized sparse fine-tuning stochastically distributes parameters. As illustrated in Figure \ref{fig2}(a), this irregular allocation frequently produces all-zero rows within $B_i$, obstructing specific information pathways.

To quantify this effect, assume a uniform random sparsity model with global sparsity ratio $s$. For a fixed submatrix $B_i$, the expected number of trainable entries is $n = s \cdot (d_{\mathrm{in}} d_{\mathrm{out}} / k)$. The probability that a given row in $B_i$ contains no non-zero elements is approximately $(1 - 1/d_{\mathrm{out}})^n$. The expected number of all-zero rows is
\begin{equation}
\mathbb{E}[\text{zero rows}]
= d_{\mathrm{out}} \left(1 - \frac{1}{d_{\mathrm{out}}}\right)^n.
\label{eq4}
\end{equation}

For $d_{\mathrm{in}} = d_{\mathrm{out}} = 4096$ and $k=32$, setting the sparsity ratio to $s=0.008$ provides a parameter budget comparable to LoRA with rank $r=16$. Under this configuration, we obtain $\mathbb{E}[\text{zero rows}] \approx 1470.9$, meaning that nearly $35.9\%$ of output dimensions receive no contribution from a given input sub-vector. This substantial disconnection reveals an inherent structural weakness of decentralized sparse fine-tuning.

\subsection{Regularized Sparsity Pattern}\label{sec3.2}

To overcome the information degradation inherent in decentralized sparse methods, we introduce the Regularized Sparsity Pattern (RSP) as the core intra-layer component of LoST. Unlike decentralized sparse fine-tuning methods based on saliency estimation or random masking, RSP enforces a deterministic and structured placement of trainable parameters, ensuring complete information propagation while maintaining parameter efficiency.

As illustrated in Figure~\ref{fig2}(b), we impose a regular pattern on the incremental matrix $\Delta W$. Specifically, $\Delta W$ is partitioned into $k$ vertical submatrices $\{B_1,\dots,B_k\}$ according to input sub-vectors, where each submatrix has width $b=d_{\mathrm{in}}/k$. Each $B_i$ is further divided into $m=d_{\mathrm{out}}/b$ stacked square blocks $\{D_{i,1},\dots,D_{i,m}\}$ with side length $b$. Within each block, only the main diagonal entries are activated. Formally, the mask $\mathcal{M}$ satisfies that an entry at local coordinate $(u,v)$ in block $D_{i,j}$ is non-zero iff $u=v$. This block-diagonal construction ensures that every row in $B_i$ contains exactly one non-zero element, guaranteeing that features from each input sub-vector propagate to all output dimensions. This fixes the trainable parameter count:

\begin{equation}
\mathrm{Params}
= \sum_{i=1}^{k}\sum_{j=1}^{m}\mathrm{diag}(D_{i,j})
= k\cdot d_{\mathrm{out}}.
\label{eq5}
\end{equation}

For context, in a standard LLaMA-3-8B projection layer where $d_{\mathrm{in}}\!=\!d_{\mathrm{out}}\!=\!4096$, setting $k\!=\!32$ yields a parameter budget that exactly matches that of LoRA with rank $r\!=\!16$.

\begin{figure}[t]
\centering
\includegraphics[width=\linewidth]{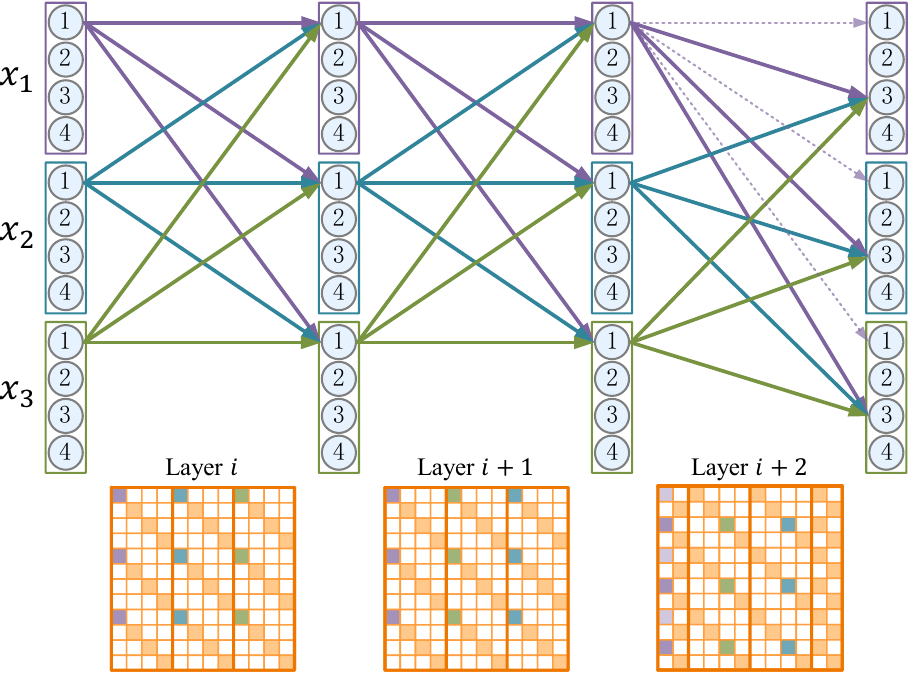}
\caption{The PSM diversifies information pathways by sliding partition boundaries across layers.}
\label{fig3}
\end{figure}

Crucially, RSP provides two fundamental advantages. First, the mask is deterministically defined by $k$, completely bypassing the instability and computational overhead of data-driven warm-up phases. Second, RSP reconciles stability with high expressivity. Compared with LoRA, which constrains $\Delta W$ to a low-rank subspace ($r \ll d_{\mathrm{in}}$), RSP produces a structurally full-rank update matrix due to its linearly independent active elements. This structural property enables LoST to capture complex, high-dimensional task variations that are often compressed or lost in low-rank projections.

\subsection{Pattern Sliding Mechanism}

While RSP ensures complete intra-layer information coverage, applying this identical pattern across all layers consistently maps specific elements of the $i$-th input sub-vector to the same output dimensions, which creates static inter-layer information pathways as shown in Figure \ref{fig3}.

To alleviate this issue, we propose the Pattern Sliding Mechanism (PSM), which diversifies inter-layer information flow via a systematic layer-wise sliding strategy. Instead of using independent patterns per layer or a single global pattern, PSM partitions layers into groups and progressively shifts the partition boundaries of the submatrices $[B_1, \dots, B_k]$ across groups.

Formally, given $L$ network layers, we divide them into $N$ uniform groups of size $\tau=\lceil L / N \rceil$. For any layer $l$, its group index is given by $g = \lceil l / \tau \rceil$. To introduce structural diversity, we define the sliding step $\delta=\lfloor b/N \rfloor$, where $b=d_{\mathrm{in}}/k$ denotes the submatrix width that is detailed in Section~\ref{sec3.2}. The boundary offset for the sparsity pattern at layer $l$ is:
\begin{equation}
\mathrm{offset}^{(l)} = (g - 1) \cdot \delta.
\label{eq6}
\end{equation}

When $\mathrm{offset}^{(l)} > 0$, we prepend an additional submatrix $B_0$ to accommodate the shifted boundaries, yielding a modified structure $\Delta W^{(l)}=[B_0^{(l)}, B_1^{(l)}, \dots, B_k^{(l)}]$. Following Section~\ref{sec3.2}, each submatrix is partitioned into square blocks with only diagonal elements activated.
As illustrated in Figure \ref{fig3}, PSM not only shifts the information pathways of existing elements but also introduces additional pathways for a small subset (denoted by dashed lines), thereby substantially enhancing representational diversity and cross-layer interaction with negligible implementation overhead.

%% file: sections/experiments.tex
\section{Experiments and Results}
\subsection{Baselines}
To comprehensively evaluate the effectiveness of LoST framework, we compare it against FFT and two primary PEFT paradigms: low-rank adaptation and sparse fine-tuning. For low-rank methods, we select the widely adopted LoRA \cite{hu2022lora} and its advanced variants, including AdaLoRA \cite{zhang2023adalora}, DoRA \cite{liu2024dora}, and PiSSA \cite{meng2024pissa}. For sparse fine-tuning, our baselines cover both predefined and data-driven strategies, including SpaRTA \cite{rios2025sparsity}, S$^2$FT \cite{yang2024s}, SMT \cite{he2025smt}, and SpIEL \cite{ansell2024scaling}.

\input{sections/cr-table}

\input{sections/math-table}

\input{sections/vision-table}

\subsection{Datasets}
We evaluate the generalization capability of LoST across 21 downstream tasks spanning four domains. The appendix gives the results for the three additional commonsense backbones and four GLUE tasks.
\begin{itemize}
\item \textbf{Commonsense Reasoning}: We fine-tune LLaMA-7B and LLaMA-13B \cite{touvron2023llama}, LLaMA2-7B \cite{touvron2023llama2}, and LLaMA3-8B \cite{grattafiori2024llama} on Commonsense170K and evaluate on the eight tasks in Table~\ref{tab1} \cite{hu2023llm}.
\item \textbf{Arithmetic Reasoning}: To assess mathematical reasoning capabilities, we fine-tune LLaMA-7B on Math10K~\cite{hu2023llm} and evaluate it on five arithmetic benchmarks.
\item \textbf{Image Classification}: For the vision experiments, we fine-tune the pre-trained CLIP ViT-B/32 model \cite{radford2021learning} on each of the six image classification benchmarks in Table~\ref{tab8}.
\item \textbf{Code Generation}: Using LLaMA2-7B as the base model, we fine-tune on a 100K subset of Code-Feedback \cite{zheng2024opencodeinterpreter} and evaluate its coding proficiency on HumanEval \cite{chen2021evaluating} and MBPP~\cite{austin2021program}.
\end{itemize}

\subsection{Comparative Results}
We evaluate LoST against FFT and advanced PEFT baselines, including LoRA variants and sparse approaches.

\subsubsection{Commonsense Reasoning}
As shown in Table~\ref{tab1}, LoST achieves the highest average accuracy on LLaMA3-8B at 88.4\%, surpassing FFT by 4.8 percentage points. Unlike low-rank methods (e.g., LoRA, DoRA) constrained by expressivity bottlenecks, LoST utilizes structurally full-rank localized blocks to capture rich high-dimensional features. Furthermore, LoST mitigates the information degradation typical of decentralized sparse strategies (e.g., SMT, SpIEL). Even under extreme parameter constraints, the lightweight LoST* variant achieves 88.3\% with only 0.45\% trainable parameters, surpassing S\textsuperscript{2}FT and DoRA, confirming that the synergy of RSP and PSM establishes a robust and expressive structural foundation for efficient adaptation.

\subsubsection{Arithmetic Reasoning}
Table~\ref{tab2} demonstrates that LoST effectively captures the complex logical dependencies required for arithmetic reasoning. On LLaMA-7B, LoST achieves an average accuracy of 72.8\%, substantially outperforming low-rank baselines including LoRA at 69.4\% and DoRA at 69.3\%. This gap highlights the expressivity limitations of low-rank updates on logic-intensive tasks. Moreover, the lightweight LoST* variant attains 71.5\% accuracy using only 0.53\% parameters, surpassing the saliency-based SMT which requires a much larger 1.26\% budget. These findings confirm that RSP enables more efficient and reliable information propagation than \mbox{decentralized sparse strategies}.

\subsubsection{Image Classification}
\input{sections/vision-results}

\input{sections/code-results}

\subsection{Ablation Study}
\begin{table}[t]
    \centering

    \renewcommand{\arraystretch}{1.2}
    \small
    \setlength{\tabcolsep}{2.5pt}
    \begin{tabular}{cccc}
        \toprule
        \textbf{Model} & \textbf{Method} & \textbf{\# Param($\%$)} & \textbf{Avg.} \\
        \midrule
        \multirow{5}{*}{LLaMA3-8B}
        & LoRA & 0.70 & 85.0 \\
        & SMT & 3.01 & 87.2 \\
        & \textbf{LoST (w/o PSM)} & 0.44 & 87.8 \\
        & \textbf{LoST (sliding only)} & 0.44 & \underline{88.1} \\
        & \textbf{LoST (w/ full PSM)} & 0.45 & \textbf{88.3} \\
        \bottomrule
    \end{tabular}
    \caption{PSM ablation on LLaMA3-8B (LoST*, Table~\ref{tab1}). Sliding clips boundary blocks. Full PSM restores their row coverage.}
    \label{tab6}
\end{table}

\input{sections/sensitivity-width}

\input{sections/mechanism}

\input{sections/sensitivity-groups}

\input{sections/training-analysis}

%% file: sections/cr-table.tex
\begin{table*}[ht]

\centering
\setlength{\tabcolsep}{4pt}
\small
\begin{tabular}{c c c c c c c c c c c c}
\toprule
\textbf{Model} & \textbf{Method} & \textbf{\# Param($\%$)} & \textbf{BoolQ} & \textbf{PIQA} & \textbf{SIQA} & \textbf{HellaS.} & \textbf{WinoG.} & \textbf{ARC-e} & \textbf{ARC-c} & \textbf{OBQA} &\textbf{Avg.} \\
\midrule
\multirow{11}{*}[-1ex]{LLaMA3-8B} & FFT & 100 & 73.9 & 86.2 & 79.1 & 93.1 & 85.8 & 88.1 & 78.2 & 84.0 & 83.6 \\
\addlinespace[1pt]
\cdashline{2-12}
\addlinespace[3pt]
& LoRA & 0.70 & 74.6 & 88.4 & 80.8 & 95.3 & 85.9 & 89.6 & 80.1 & 85.4 & 85.0 \\
& DoRA & 0.71 & 76.1 & 88.3 & 80.6 & 95.2 & 86.7 & 90.4 & 80.3 & 88.2 & 85.7 \\
& LoFT & 0.35 & 75.6 & 88.9 & 80.4 & 95.6 & 86.1 & 91.2 & 80.9 & 86.4 & 85.6 \\
& SpIEL & 0.70 & 72.1 & 83.6 & 80.0 & 91.8 & 85.4 & 91.2 & 76.8 & 80.8 & 82.7 \\
& SpaRTA & 0.44 & 75.6 & 90.3 & \underline{82.9} & 95.1 & 89.0 & 93.2 & 82.9 & 89.2 & 87.3 \\
& SMT & 3.01 & 75.1 & 89.9 & 82.4 & \underline{96.3} & 88.8 & 92.6 & 82.8 & 89.6 & 87.2 \\
& S$^2$FT & 0.70 & 75.0 & 89.0 & 80.7 & \textbf{96.5} & 88.0 & 92.5 & 83.4 & 87.8 & 86.6 \\
& DiaBlo & 1.04 & 75.8 & \textbf{90.8} & 80.7 & 95.6 & \underline{89.9} & 93.4 & 83.0 & 89.2 & 87.3 \\
& \textbf{LoST*} & 0.45 & \textbf{76.9}	& \textbf{90.8}	& \textbf{83.3} 	& 96.0 	& 89.3	& \underline{94.1} 	& \underline{84.2}	& \textbf{91.6}	& \underline{88.3} \\
& \textbf{LoST} & 0.90 & \underline{76.6} & \underline{90.7} & 82.5 & 96.1 & \textbf{90.1} & \textbf{94.3} & \textbf{85.5} & \underline{91.4} & \textbf{88.4} \\
\bottomrule
\end{tabular}
\caption{Results on eight commonsense reasoning tasks with LLaMA3-8B. LoST uses $b=64$ by default on reasoning tasks and $b=128$ in its lightweight variant (LoST*). Best scores are \textbf{bold} and second-best scores are \underline{underlined}.}
\label{tab1}
\end{table*}

%% file: sections/math-table.tex
\begin{table*}[ht]

\centering
\setlength{\tabcolsep}{7pt}
\small
\begin{tabular}{c c c c c c c c c}
\toprule
\textbf{Model} & \textbf{Method} & \textbf{\# Param($\%$)} & \textbf{GSM8k}	& \textbf{SingleEq}	& \textbf{SVAMP}	& \textbf{MultiArith}	& \textbf{AddSub} & \textbf{Avg.} \\
\midrule
\multirow{6}{*}{LLaMA-7B} & LoRA & 0.86 & 35.4	& 83.2	& 52.1	& 92.8	& 83.4	& 69.4 \\
& DoRA & 0.84 & 35.2	& 83.7	& 51.8	& 92.8	& 82.8	& 69.3 \\
& SpaRTA & 0.53 & 39.6	& 88.4	& 47.0	& 93.7	& 82.5	& 70.2 \\
& SMT & 1.26 & 35.6	& 85.3	& \textbf{54.8}	& 93.4	& \textbf{86.8}	& 71.2 \\
& \textbf{LoST*} & 0.53 & \textbf{40.6}	& \underline{88.6}	& 49.3 	& \underline{95.7} 	& 83.3	& \underline{71.5} \\
& \textbf{LoST} & 1.06 & \underline{40.4}	& \textbf{89.8}	& \underline{52.5}	& \textbf{95.8}	& \underline{85.6}	& \textbf{72.8} \\
\bottomrule
\end{tabular}
\caption{Comparison among various fine-tuning methods for LLaMA-7B on five arithmetic reasoning tasks.}
\label{tab2}

\end{table*}

%% file: sections/vision-table.tex
\begin{table*}[ht]
\renewcommand{\arraystretch}{1.1}
\centering
\small
\begin{tabular}{c c c c c c c c c c}
\toprule
\textbf{Model} & \textbf{Method} & \textbf{\# Param($\%$)} & \textbf{Cars}	& \textbf{DTD}	& \textbf{EuroSAT}	& \textbf{GTSRB}	& \textbf{RESISC45} & \textbf{SVHN} & \textbf{Avg.} \\
\midrule
\multirow{9}{*}[-1ex]{ViT-B/32}
& FFT & 100 & 60.3	& 73.9	& \textbf{99.0}	& 98.3	& \underline{93.7}	& 96.8	& 87.0 \\
\addlinespace[1pt]
\cdashline{2-10}
\addlinespace[3pt]
& LoRA & 1.49 & 41.0	& 70.2	& 98.7	& 96.5	& 90.4	& 95.4	& 82.0 \\
& DoRA & 1.49 & 40.8	& 71.9	& \underline{98.9} 	& 97.7 & 90.2	& 95.5	& 82.5 \\
& PiSSA & 1.49 & 40.4	& 69.6	& 98.5 	& 95.8 	& 90.6	& 95.8	& 81.8 \\
& GOAT & 2.24 & 53.5 & \underline{75.3}	& 98.8 	& 98.2 	& 93.5	& 96.6	& 86.0 \\
& SpaRTA & 1.60 & 58.4	& 70.4	& 98.7 	& 97.9 	& 92.9	& 96.4	& 85.8 \\
& DiaBlo & 1.70 & \underline{63.7} & 73.7 & 98.6 & 98.0 & 93.6 & 96.5 & 87.3 \\
& \textbf{LoST*} & 0.97 & 63.3	& 73.8	& 98.6 	& \textbf{98.7} & 93.6	& \underline{96.9}	& \underline{87.5} \\
& \textbf{LoST} & 1.70 & \textbf{67.6}	& \textbf{75.7}	& 98.7 	& \underline{98.5} 	& \textbf{93.8}	& \textbf{97.0}	& \textbf{88.5} \\
\bottomrule
\end{tabular}
\caption{Comparison among various fine-tuning methods for CLIP ViT-B/32 on six datasets.}
\label{tab8}
\end{table*}

%% file: sections/vision-results.tex
Table~\ref{tab8} reports the results on six image classification datasets using CLIP ViT-B/32. LoST achieves the highest average accuracy of 88.5\%, outperforming FFT by 1.5 percentage points. In comparison, low-rank methods exhibit clear performance gaps: LoRA, DoRA, and PiSSA obtain average accuracies of 82.0\%, 82.5\%, and 81.8\%, respectively. The recent low-rank method GOAT improves the average accuracy to 86.0\%, but still remains 2.5 percentage points below LoST while using more trainable parameters. These results are consistent with the expressivity limitation of low-rank adaptation discussed in Section~\ref{sec:low-rank}, as constraining the update to a low-dimensional subspace may restrict the modeling of complex high-dimensional feature variations. LoST also performs favorably against sparse fine-tuning methods. SpaRTA achieves an average accuracy of 85.8\% with 1.60\% trainable parameters, whereas LoST reaches 88.5\% with a comparable parameter budget of 1.70\%. Moreover, LoST* achieves 87.5\% using only 0.97\% trainable parameters, surpassing both SpaRTA and FFT. These results further demonstrate the effectiveness of the deterministic and structured placement of trainable parameters in RSP, which ensures complete information propagation while retaining the high expressivity of sparse fine-tuning. The consistent improvements across diverse image classification datasets also show that LoST can be effectively applied beyond language models.

%% file: sections/code-results.tex
\begin{table}[t]

\centering
\small
\setlength{\tabcolsep}{4pt}
\begin{tabular}{c c c c c}
\toprule
\textbf{Method} & \textbf{\# Param($\%$)} & \textbf{HumanEval}	& \textbf{MBPP} & \textbf{Avg.} \\
\midrule
FFT & 100 & 21.3	& 35.6 & 28.5 \\
\addlinespace[1pt]
\cdashline{1-5}
\addlinespace[3pt]
LoRA & 4.75 & 18.9 	& 35.6 	& 27.3 \\
DoRA & 4.76 & 23.8 & \underline{38.9} 	& 31.4 \\
PiSSA & 4.75 & 22.6 & \underline{38.9}	& 30.8 \\
AdaLoRA & 2.37 & 24.4 & 38.6 & 31.5 \\
SpaRTA & 0.76 & \underline{27.4} & 36.0 & 31.7 \\
DiaBlo & 1.50 & 26.2 & 37.6 & \underline{31.9} \\
\textbf{LoST} & 0.75 & \textbf{29.3}	& \textbf{41.8}	& \textbf{35.6} \\
\bottomrule
\end{tabular}
\caption{Comparison among various fine-tuning methods for LLaMA2-7B on code generation task.}
\label{tab4}

\end{table}

\subsubsection{Code Generation}
Code generation requires capturing rigid syntactic structures, serving as a rigorous testbed for adaptation expressivity. Table~\ref{tab4} shows LoST substantially outperforms baselines on LLaMA2-7B, achieving a 35.6\% average score, surpassing FFT at 28.5\% and DoRA at 31.4\%. Furthermore, LoST requires only a 0.75\% parameter budget compared to 4.75\% for LoRA. These results demonstrate that structured sparsity delivers the precise, high-rank updates essential for programming logic under strict parameter constraints.

%% file: sections/sensitivity-width.tex
\begin{figure}[t]
    \centering
    \includegraphics[width=0.98\linewidth]{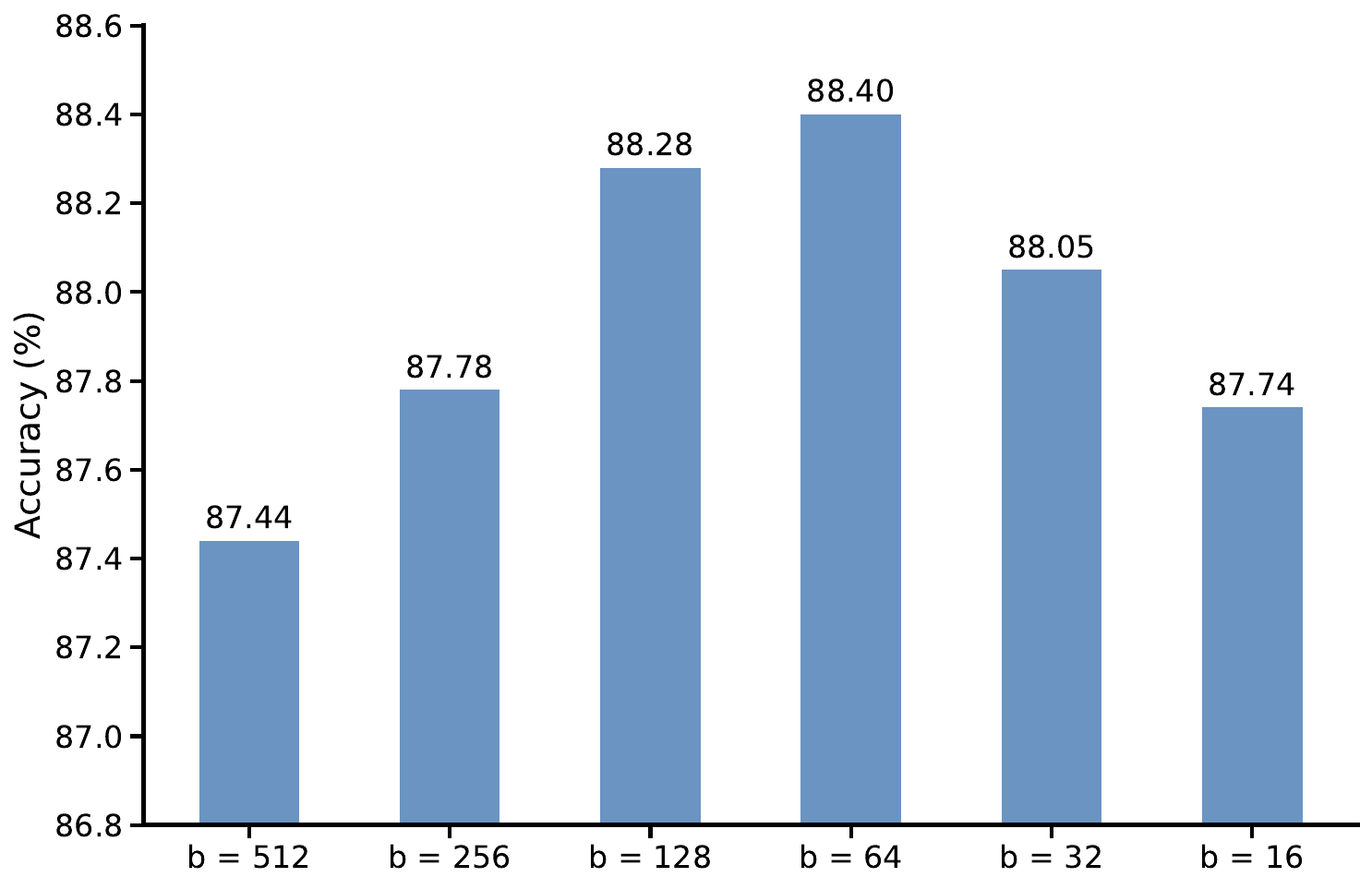}

    \caption{Ablation study on the submatrix width $b$.}
    \label{fig4}

\end{figure}

We first study the impact of the submatrix width $b$, which directly controls the overall parameter budget of LoST. A smaller $b$ leads to more blocks and thus more trainable parameters.
As shown in Figure~\ref{fig4}, as $b$ decreases from 512 to 64, the average accuracy steadily increases from 87.44\% to a peak of 88.40\%, an upward trend demonstrating that allocating more trainable parameters initially enhances the representational capacity of the model.
However, continuing to decrease $b$ beyond 64 leads to a gradual performance drop, with $b=16$ yielding 87.74\%. Such degradation implies that excessive parameterization introduces unnecessary redundancy and increases the risk of overfitting during adaptation.

%% file: sections/mechanism.tex
To systematically evaluate the contribution of PSM, we isolate the inter-layer sliding strategy on the 32-layer LLaMA3-8B model at $b=128$. As shown in Table~\ref{tab6}, the static variant with only the intra-layer RSP achieves 87.8\% average accuracy, surpassing SMT by 0.6 percentage points with about one-seventh of its trainable parameters. Sliding the blocks across layer groups and clipping them at the matrix boundaries raises accuracy to 88.1\% at the same 0.44\% parameter budget. Full PSM restores connections in the two boundary blocks so that every output row in each block has an active entry. Accuracy then reaches 88.3\% with 0.45\% trainable parameters, showing that cross-layer pattern shifting creates additional information pathways with negligible extra parameter overhead.

%% file: sections/sensitivity-groups.tex
\begin{figure}[t]
    \centering
    \includegraphics[width=0.98\linewidth]{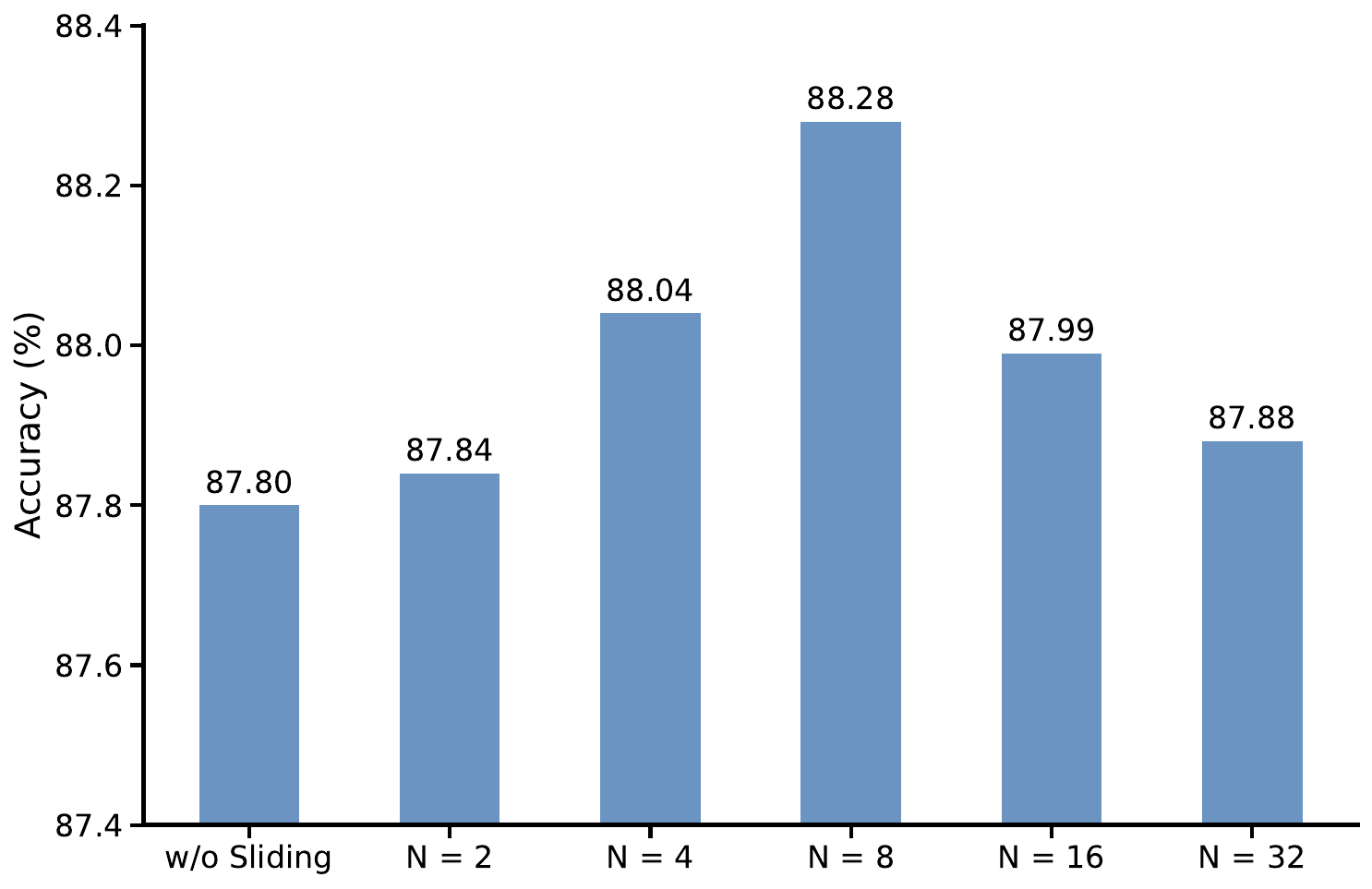}

    \caption{Ablation study on the number of groups $N$ for the PSM.}
    \label{fig5}

\end{figure}

We further analyze the sensitivity of PSM to the group number $N$. As illustrated in Figure~\ref{fig5}, performance peaks when $N$ equals eight. A moderate number of groups increases pathway diversity and prevents over-specialization to fixed mappings. In contrast, overly large $N$ fragments the propagation structure and harms feature consistency in deep networks. Based on this observation, we set $N=8$ as the default configuration for the 32-layer model.

%% file: sections/training-analysis.tex
\section{Convergence Analysis}

\begin{figure}[t]
    \centering
    \includegraphics[width=0.98\linewidth]{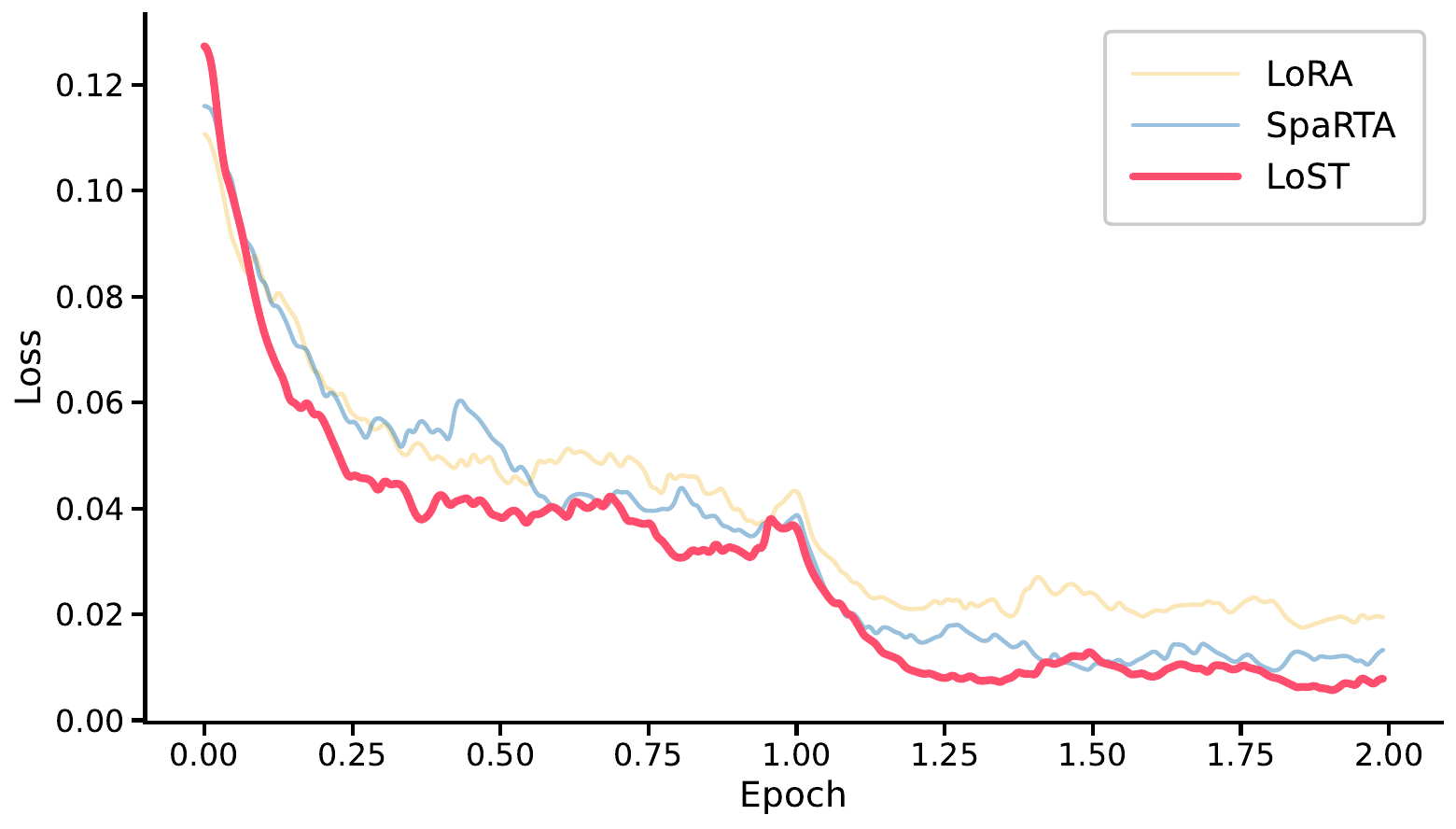}
    \caption{Training loss curves for LoST, LoRA, and SpaRTA.}
    \label{fig6}

\end{figure}

Figure~\ref{fig6} illustrates the training loss curves of LoST, LoRA, and SpaRTA. LoST converges substantially faster and achieves a lower final loss than both baselines. The loss of LoST decreases rapidly during the early training stage and stabilizes at a lower value, indicating efficient optimization and stable training dynamics. In contrast, LoRA and SpaRTA exhibit slower convergence and remain at higher loss levels throughout training, which suggests that the structured sparsity introduced by LoST enables more effective information propagation during optimization, leading to faster convergence and improved learning stability.

\section{Efficiency Analysis}

\begin{table}[ht]
\centering
\small
\setlength{\tabcolsep}{6pt}
\begin{tabular}{c c c c}
\toprule
\textbf{Method} & \textbf{Memory Cost} & \textbf{Training Time}	& \textbf{FLOPs}\\
\midrule
LoRA & 21,760 MB & 20h46min	& 2.97E+18 \\
DoRA & 23,439 MB & 38h51min	& 2.97E+18 \\
SpaRTA & 23,180 MB & 39h19min & 3.61E+18 \\
\textbf{LoST} & 22,088MB & 12h17min	& 2.41E+18 \\
\bottomrule
\end{tabular}
\caption{Comparison of memory cost, training time, and FLOPs of fine-tuning LLaMA3-8B under LoRA, DoRA, SpaRTA, and LoST.}
\label{tab:efficiency}
\end{table}

We evaluate the efficiency of LoST by measuring memory cost, training time, and FLOPs during the fine-tuning of LLaMA3-8B on commonsense reasoning (Table~\ref{tab:efficiency}). Peak memory for LoST is 22,088 MB, close to LoRA and lower than DoRA and SpaRTA. Its training run takes 12 hours and 17 minutes, compared with 20 hours and 46 minutes for LoRA and over 38 hours for DoRA and SpaRTA. The cumulative FLOP counts are $2.41\times10^{18}$ for LoST and $2.97\times10^{18}$ for LoRA and DoRA. Training schedules are given in the appendix. These results demonstrate that LoST achieves strong task adaptation with high computational efficiency.

%% file: sections/discussion-conclusion.tex
\section{Discussion}

As model scales increase, principled parameter organization becomes essential for efficient adaptation. LoST achieves this by framing parameter updates as structured information propagation. By combining RSP for complete intra-layer information coverage and PSM for controlled cross-layer diversity, LoST successfully balances structural stability with representational flexibility. Consequently, the framework can effectively capture high-dimensional task variations under strict parameter constraints across diverse tasks.

Looking ahead, future work will explore more adaptive structured sparsity to allow block allocations and sliding offsets to evolve dynamically during training via lightweight neural architecture search. Additionally, applying LoST to advanced architectures like Mixture-of-Experts or State Space Models could leverage structured sparsity to complement their unique inductive biases. Finally, extending our framework to large multimodal systems offers a highly compelling setting for efficient cross-modal alignment and fusion.

\section{Conclusion}

We propose LoST, a structured framework for adapting large-scale pre-trained models that overcomes the expressivity constraints of low-rank updates and the information degradation inherent to decentralized sparse patterns. LoST integrates RSP to guarantee complete intra-layer information propagation alongside PSM to enrich cross-layer representational flexibility. Comprehensive evaluations across 21 diverse tasks demonstrate that LoST consistently outperforms state-of-the-art PEFT methods and frequently matches or exceeds the performance of FFT with significantly fewer parameters. These findings establish LoST as a highly robust solution for resource-constrained adaptation and highlight structured sparsity as a practical paradigm for scalable fine-tuning.

\section*{Limitations}

Although LoST ensures robustness through manually specified geometric patterns, these structures remain static throughout training and do not fully exploit the heterogeneous roles of different network layers. Early layers typically require stronger regularization, while deeper layers encoding abstract concepts often benefit from flexible sparse structures. Consequently, applying a uniform spatial topology across the entire network leaves ample room for further optimization. Developing mechanisms to dynamically tailor sparsity configurations and sliding schedules to specific task complexities represents a promising direction to enhance the overall adaptability of the framework.

%% file: sections/appendix.tex
\appendix

\section{Datasets and Experimental Settings}
\subsection{Datasets}

\paragraph{Commonsense Reasoning.}
To assess the commonsense reasoning proficiency of LoST, we evaluate it on eight widely adopted benchmarks:

\begin{enumerate}
    \item \textbf{BoolQ} \cite{clark2019boolq}: A reading comprehension dataset consisting of queries that require binary (yes/no) answers based on the provided text passages.
    \item \textbf{PIQA} (Physical Interaction Question Answering) \cite{bisk2020piqa}: A benchmark designed to test physical commonsense understanding, where the model must choose the most logical and physically plausible solution from two provided options.
    \item \textbf{SIQA} (Social IQa) \cite{sap2019socialiqa}: A dataset centered on social commonsense reasoning, tasking models with inferring human motivations, emotional reactions, and social consequences within daily situations.
    \item \textbf{HellaSwag} \cite{zellers2019hellaswag}: A natural language inference challenge focused on commonsense reasoning, requiring the model to select the most sensible continuation or ending for a given narrative context.
    \item \textbf{WinoGrande} \cite{sakaguchi2021winogrande}: A large-scale pronoun resolution benchmark formulated as fill-in-the-blank problems. It requires the model to choose which of two words logically completes a sentence.
    \item \textbf{ARC-e} and \textbf{ARC-c} (AI2 Reasoning Challenge - Easy and Challenge) \cite{clark2018think}: Two subsets of the ARC dataset featuring multiple-choice science questions at the grade-school level, designed to evaluate fundamental knowledge and complex logical reasoning.
    \item \textbf{OBQA} (OpenBookQA) \cite{mihaylov2018can}: A multiple-choice question-answering dataset that assesses advanced reading comprehension by requiring multi-step logical reasoning and the integration of background knowledge.
\end{enumerate}

We fine-tune on Commonsense-170K and evaluate on the eight test sets distributed with LLM-Adapters~\cite{hu2023llm}. Each prompt contains the task instruction and answer choices under an instruction heading, followed by a response heading. We decode with four beams and a limit of 32 new tokens, extract the answer label, and compare it with the reference. Accuracy is averaged over examples within each task and then equally over the eight tasks.

\paragraph{Arithmetic Reasoning.}
To assess mathematical reasoning and the ability to follow complex logical chains, we evaluate LoST on five established arithmetic reasoning benchmarks:

\begin{enumerate}
    \item \textbf{MultiArith} \cite{roy2015solving}: A dataset consisting of math word problems that inherently require multiple arithmetic operations and multi-step logical reasoning to reach the correct solution, evaluating the model's ability to chain computations.
    \item \textbf{GSM8K} (Grade School Math 8K) \cite{cobbe2021training}: A high-quality collection of diverse grade-school math word problems. Solving these instances typically demands two to eight steps of logical deduction combined with basic arithmetic calculations.
    \item \textbf{AddSub} \cite{hosseini2014learning}: A targeted benchmark comprising arithmetic word problems that specifically focus on addition and subtraction operations. It assesses the model's capability to extract relevant numerical relationships and ignore distracting information within natural language text.
    \item \textbf{SingleEq} \cite{koncel2015parsing}: A dataset containing math word problems that can be resolved by formulating a single algebraic equation. It primarily tests the model's proficiency in translating word problems into mathematical expressions.
    \item \textbf{SVAMP} \cite{patel2021nlp}: A challenging dataset of elementary-level math word problems created by applying rigorous linguistic variations and perturbations to existing problems. It is specifically designed to evaluate the robustness of a model's reasoning process against superficial textual cues.
\end{enumerate}

We fine-tune LLaMA-7B on Math10K and use the five LLM-Adapters test sets~\cite{hu2023llm}. We generate the solution with four beams and a limit of 256 new tokens. The evaluator strips thousands separators, extracts the final number, and accepts an answer whose absolute difference from the reference is at most $10^{-3}$. The reported average gives equal weight to the five tasks.

\paragraph{Code Generation.}
To measure the programming and code synthesis abilities of the proposed LoST framework, we utilize two standard evaluation benchmarks:

\begin{enumerate}
    \item \textbf{HumanEval} \cite{chen2021evaluating}: A widely recognized dataset designed to assess functional correctness in code generation. It tests the model's proficiency in synthesizing executable Python functions directly from problem descriptions, function signatures, and docstrings.
    \item \textbf{MBPP} (Mostly Basic Python Problems) \cite{austin2021program}: A crowdsourced collection of Python programming challenges. These tasks encompass fundamental programming concepts, typical standard library usage, and foundational algorithms, serving as a reliable metric for assessing basic to intermediate coding proficiency.
\end{enumerate}

We use 100,000 Python instruction--response pairs from the CodeFeedback training split prepared by PiSSA~\cite{zheng2024opencodeinterpreter,meng2024pissa}. Following the PiSSA evaluation protocol, we pass each benchmark instruction to LLaMA2-7B and generate one completion with greedy decoding (temperature 0, up to 1,024 new tokens). We extract the generated code and evaluate it with \href{https://github.com/evalplus/evalplus}{EvalPlus} on standard HumanEval and MBPP. For each benchmark, pass@1 is the percentage of problems for which the completion passes all functional tests. We report the mean of the two scores.

\input{sections/cr-additional-tables}

\paragraph{Natural Language Understanding.}

To comprehensively evaluate the natural language understanding (NLU) competence of our proposed LoST framework, we conduct experiments on four representative tasks selected from the widely used GLUE benchmark:

\begin{enumerate}
    \item \textbf{SST-2} (Stanford Sentiment Treebank) \cite{socher2013recursive}: A binary sentiment analysis task where the model is required to predict whether the underlying polarity of a specific text snippet is positive or negative.
    \item \textbf{CoLA} (Corpus of Linguistic Acceptability) \cite{warstadt2019neural}: A linguistic classification dataset designed to assess syntactic knowledge. The task is to judge whether an English sentence is grammatically acceptable.
    \item \textbf{QQP} (Quora Question Pairs) \cite{wang2017bilateral}: A semantic equivalence detection benchmark. In this task, the model must classify whether two distinct questions sourced from the Quora community forum are exact paraphrases of each other.
    \item \textbf{RTE} (Recognizing Textual Entailment) \cite{giampiccolo2007third}: A natural language inference challenge that tests the model's logical deduction capabilities by asking it to assess whether a given premise text entails a corresponding hypothesis.
\end{enumerate}

We fine-tune on each GLUE training split and evaluate on its development split, truncating inputs to 128 tokens. We report Matthews correlation for CoLA and accuracy for SST-2, QQP, and RTE. The four metrics are multiplied by 100 and averaged with equal weight.

\paragraph{Image Classification.}
We evaluate transfer to vision on six image classification benchmarks:

\begin{enumerate}
    \item \textbf{Cars (Stanford Cars)} \cite{krause20133d}: Focused on fine-grained vehicle categorization, this dataset contains 16,185 images distributed among 196 distinct automobile classes, with an equal allocation of samples between the training and evaluation splits.
    \item \textbf{DTD (Describable Textures Dataset)} \cite{cimpoi2014describing}: A collection dedicated to the recognition of visual textures. It encompasses 5,640 images divided into 47 semantic categories, providing roughly 120 instances for each texture type.
    \item \textbf{EuroSAT} \cite{helber2019eurosat}: Aimed at land use and land cover classification, this benchmark provides 27,000 geo-referenced satellite observations that are categorized into 10 specific environmental classes.
    \item \textbf{GTSRB (German Traffic Sign Recognition Benchmark)} \cite{stallkamp2011german}: A comprehensive dataset widely used for autonomous driving applications, featuring more than 50,000 real-world images that cover 43 different types of traffic signs.
    \item \textbf{RESISC45} \cite{cheng2017remote}: Designed for remote sensing scene understanding, this corpus consists of 31,500 aerial images spread uniformly across 45 scene categories, yielding exactly 700 images per class.
    \item \textbf{SVHN (Street View House Numbers)} \cite{netzer2011reading}: A real-world benchmark for digit recognition sourced from street-level imagery. It consists of 10 numeric classes, providing 73,257 instances for training, 26,032 for testing, and over 530,000 additional, less challenging training examples.
\end{enumerate}

We train a separate CLIP ViT-B/32 classifier on each dataset and report top-1 test accuracy. The average is the unweighted mean across the six datasets~\cite{fan2025make}.

\paragraph{Data Availability.}
\href{https://github.com/AGI-Edgerunners/LLM-Adapters}{LLM-Adapters} provides the reasoning datasets and evaluation scripts. The code generation train and test splits are available in the \href{https://huggingface.co/datasets/fxmeng/pissa-dataset}{PiSSA dataset release}. The \href{https://huggingface.co/datasets/nyu-mll/glue}{GLUE release} provides the four NLU tasks. The \href{https://github.com/Facico/GOAT-PEFT#download-datasets}{GOAT data preparation instructions} cover the image benchmarks.

\subsection{Experimental Settings}
\input{sections/experimental-settings}

\ifstandalonesupplement
\input{sections/psm-task-results}
\fi

\section{Parameter Analysis}
The trainable-parameter ratio is the number of trainable parameters divided by the backbone parameter count. With a fixed mask, we count the active entries of $S$ in each adapted projection and sum across layers. For RSP, each of the $k$ submatrices in one projection contributes $d_{\mathrm{out}}$ trainable entries, giving
\begin{equation}
\mathrm{Params}_{\mathrm{RSP}} = \sum_{i=1}^{k} \mathrm{Params}_{B_i} = k \cdot d_{\mathrm{out}}.
\label{eq:appendix_rsp_params}
\end{equation}

To evaluate this memory efficiency, we formulate the parameter footprint of standard Low-Rank Adaptation. A low-rank incremental matrix decomposes into two smaller matrices with dimensions $d_{\mathrm{out}} \times r$ and $r \times d_{\mathrm{in}}$. The total parameter requirement is explicitly formulated as:
\begin{equation}
\mathrm{Params}_{\mathrm{LoRA}} = r \cdot d_{\mathrm{in}} + r \cdot d_{\mathrm{out}}.
\label{eq:appendix_lora_params}
\end{equation}

In standard Transformer self-attention modules with equivalent input and output dimensions $d_{\mathrm{in}} = d_{\mathrm{out}} = d$, this requirement simplifies to $2 \cdot r \cdot d$. Under the identical dimensional setting, the Regularized Sparsity Pattern requires $k \cdot d$ parameters. Setting $k = 2 \cdot r$ therefore gives RSP and LoRA the same parameter budget.

For the query projection layer of the LLaMA-3-8B architecture with a hidden dimension of $4096$, configuring our framework with $k = 32$ partitions yields exactly $131,072$ trainable parameters. The same projection has exactly as many trainable parameters with a rank-16 adapter.

Extending this analysis to the inter-layer Pattern Sliding Mechanism, the layer-wise boundary shifts minimally modify the parameter budget. For any layer $l$ where the sliding offset satisfies $\mathrm{offset}^{(l)} > 0$, the shifted boundaries necessitate the prepending of an additional submatrix $B_0^{(l)}$. Consequently, the incremental weight structure extends to $k+1$ submatrices. The total number of trainable parameters for layers influenced by the sliding mechanism is calculated as:
\begin{equation}
\mathrm{Params}_{\mathrm{PSM}} = \sum_{i=0}^{k} \mathrm{Params}_{B_i^{(l)}} = (k + 1) \cdot d_{\mathrm{out}}.
\label{eq:appendix_psm_params}
\end{equation}

This derivation confirms that the structural diversity introduced by the sliding operations scales the budget by merely a single multiple of the output dimension.

\section{Additional Experimental Results}
\input{sections/cr-additional}

\subsection{Sliding and Boundary Handling}
Table~\ref{tab:psm-clipped} reports the eight task scores for the three LoST variants. The first uses a fixed RSP across layers. The second shifts the blocks and clips them at the matrix boundaries. Full PSM also restores connections in the two boundary blocks.

\ifstandalonesupplement
\input{sections/coverage}
\input{sections/coverage-table}
\else

\input{sections/coverage-table}
\input{sections/coverage}
\fi

\input{sections/nlu-results}

%% file: sections/cr-additional-tables.tex
\begin{table*}[ht]
\renewcommand{\arraystretch}{1.1}
\centering
\setlength{\tabcolsep}{4pt}
\small
\begin{tabular}{c c c c c c c c c c c c}
\toprule
\textbf{Model} & \textbf{Method} & \textbf{\# Param($\%$)} & \textbf{BoolQ} & \textbf{PIQA} & \textbf{SIQA} & \textbf{HellaS.} & \textbf{WinoG.} & \textbf{ARC-e} & \textbf{ARC-c} & \textbf{OBQA} &\textbf{Avg.} \\
\midrule
ChatGPT & - & - & 73.1 & 85.4 & 68.5 & 78.5 & 66.1 & 89.8 & 79.9 & 74.8 & 77.0 \\
\midrule
\multirow{10}{*}[-1ex]{LLaMA-7B} & FFT & 100 & 70.3 & 84.2 & 80.1 & 92.3 & \textbf{85.4} & 86.6 & \underline{72.8} & 83.4 & 81.9 \\
\addlinespace[1pt]
\cdashline{2-12}
\addlinespace[3pt]
& LoRA & 0.83 & 67.5 & 80.8 & 78.2 & 83.4 & 80.4 & 78.0 & 62.6 & 79.1 & 76.3 \\
& DoRA & 0.84 & 69.7 & 83.4 & 78.6 & 87.2 & 81.0 & 81.9 & 66.2 & 79.2 & 78.4 \\
& LoFT & 0.42 & 68.6 & 82.8 & 78.3 & 82.7 & 73.3 & 80.3 & 64.3 & 78.4 & 76.1 \\
& SpIEL & 0.84 & 67.7 & 81.2 & 78.6 & 84.0 & 80.2 & 78.3 & 62.8 & 78.8 & 76.5 \\
& SpaRTA & 0.53 & 72.7 & 84.5 & 80.2 & 85.8	& 83.0  & 86.9	& 72.2	& 82.4 	& 81.0 \\
& SMT & 4.91 & 72.0 & 82.9 & 80.7 & \underline{93.3} & 82.4 & 86.1 & 70.6 & 83.0 & 81.4 \\
& S$^2$FT & 0.81 & 72.7 & 83.7 & 79.6 & \textbf{93.4} & 83.5 & 86.1 & 72.2 & 83.4 & 81.8 \\
& \textbf{LoST*} & 0.53 & \textbf{73.7} & \underline{84.9} & \textbf{81.7} & 87.5 & \underline{84.6} & \underline{87.2} & \textbf{73.2} & \underline{84.0} & \underline{82.1} \\
& \textbf{LoST} & 1.06 & \underline{73.4} & \textbf{85.4} & \underline{81.3} & 88.2 & 84.3 & \textbf{87.3} & 72.5 & \textbf{86.2} & \textbf{82.3} \\
\midrule
\multirow{11}{*}[-1ex]{LLaMA2-7B} & FFT & 100 & \textbf{74.7} & 84.9 & 78.7 & 93.7 & 84.1 & 87.5 & 75.2 & 85.0 & 83.0 \\
\addlinespace[1pt]
\cdashline{2-12}
\addlinespace[3pt]
& LoRA & 0.83 & 69.8 & 79.9 & 79.5 & 83.6 & 82.6 & 79.8 & 64.7 & 81.0 & 77.6 \\
& DoRA & 0.84 & 71.8 & 83.7 & 76.0 & 89.1 & 82.6 & 83.7 & 68.2 & 82.4 & 79.7 \\
& LoFT & 0.42 & 71.8 & 83.5 & 79.0 & 90.6 & 82.7 & 84.4 & 70.7 & 81.0 & 80.5 \\
& SpIEL & 0.83 & 70.5 & 80.6 & 80.8 & 85.8 & 83.4 & 81.2 & 65.8 & 81.8 & 78.7 \\
& SpaRTA & 0.53 & 73.6	& 85.4	& 81.1	& 90.7	& 85.4	& 87.9	& 74.2	& 84.6	& 82.9  \\
& SMT & 4.91 & 72.6 & 85.2 & \textbf{82.0} & \textbf{94.4} & \underline{85.7} & 87.8 & 74.5 & 85.0 & 83.4 \\
& S$^2$FT & 0.81 & 72.9 & \textbf{86.1} & 80.2 & \underline{94.3} & 85.5 & 87.2 & 74.6 & 83.4 & 83.0 \\
& DiaBlo & 1.04 & 73.9 & 84.8 & 81.7 & 90.0 & 85.0 & 87.9 & \underline{76.8} & \textbf{86.8} & 83.4 \\
& \textbf{LoST*} & 0.53 & 74.0 & 85.4 & \underline{81.8} & 91.0 & \underline{85.7} & \underline{88.5} & \underline{76.8} & \underline{86.2} & \underline{83.7} \\
& \textbf{LoST} & 1.06 & \underline{74.3} & \underline{85.9} & 81.6 & 90.9 & \textbf{87.0} & \textbf{89.8} & \textbf{77.1} & 84.8 & \textbf{83.9} \\
\bottomrule
\end{tabular}
\caption{Comparison among various fine-tuning methods for LLaMA-7B and LLaMA2-7B on eight commonsense reasoning tasks.}
\label{tab7}
\end{table*}

\ifstandalonesupplement
\begin{table*}[ht]
\else
\begin{table*}[!t]
\fi

\centering
\setlength{\tabcolsep}{4pt}
\small
\begin{tabular}{c c c c c c c c c c c c}
\toprule
\textbf{Model} & \textbf{Method} & \textbf{\# Param($\%$)} & \textbf{BoolQ} & \textbf{PIQA} & \textbf{SIQA} & \textbf{HellaS.} & \textbf{WinoG.} & \textbf{ARC-e} & \textbf{ARC-c} & \textbf{OBQA} &\textbf{Avg.} \\
\midrule
\multirow{10}{*}[-1ex]{LLaMA-13B} & FFT & 100 & \underline{74.5} & 86.3 & 81.3 & 94.4 & 86.9 & 89.7 & 77.9 & 88.8 & \underline{85.0} \\
\addlinespace[1pt]
\cdashline{2-12}
\addlinespace[3pt]
& LoRA & 0.67 & 72.1 & 83.5 & 80.5 & 90.5 & 83.7 & 82.8 & 68.3 & 82.4 & 80.5 \\
& DoRA & 0.68 & 72.4 & 84.9 & 81.5 & 92.4 & 84.2 & 84.2 & 69.6 & 82.8 & 81.5 \\
& SpIEL & 0.68 & 73.2 & 84.3 & 81.4 & 91.2 & 84.1 & 83.1 & 68.8 & 82.8 & 81.1 \\
& SpaRTA & 0.68 & 71.3 & \underline{87.3} & \underline{81.9} & 90.1 & 86.9 & 88.7 & 74.9 & 88.8 & 83.7 \\
& SMT & 4.91 & 72.6 & 86.1 & \underline{81.9} & \textbf{95.0} & 86.1 & 88.2 & 77.1 & 87.4 & 84.3 \\
& S$^2$FT & 0.65 & 74.2 & 85.7 & 80.7 & \underline{94.9} & 86.4 & 88.4 & 76.3 & 87.8 & 84.3 \\
& DiaBlo & 1.06 & \textbf{74.7} & 86.9 & 81.2 & 91.5 & \textbf{87.4} & \underline{89.8} & \underline{78.2} & 90.2 & 84.9 \\
& \textbf{LoST*} & 0.43 & 73.3 & \underline{87.3} & \textbf{82.1} & 90.1 & \underline{87.2} & 88.9 & 77.1 & \underline{90.6} & 84.6 \\
& \textbf{LoST} & 0.86 & 73.6 & \textbf{87.9} & \textbf{82.1} & 90.6 & 86.7 & \textbf{90.6} & \textbf{78.9} & \textbf{91.0} & \textbf{85.2} \\
\bottomrule
\end{tabular}
\caption{Comparison among various fine-tuning methods for LLaMA-13B on eight commonsense reasoning tasks. The best and suboptimal results are indicated in \textbf{bold} and \underline{underlined}, respectively.}
\label{tab:commonsense13b}
\end{table*}

%% file: sections/experimental-settings.tex
\paragraph{Hardware and Initialization.}
The training server has four NVIDIA GeForce RTX 3090 GPUs with 24\,GB of memory each. We use FP16 mixed precision for commonsense reasoning, FP32 for natural language understanding, and BF16 mixed precision for arithmetic reasoning, code generation, and image classification. We optimize the trainable parameters with AdamW. The sparse update values are initialized to zero, so each adapted projection starts at its pre-trained value. The masks remain fixed throughout training.

\paragraph{Language Models.}
For commonsense and arithmetic reasoning we adapt the query, key, and value projections in attention and the up and down projections in the feed-forward network. For the reasoning tasks, the default LoST configuration uses $b=64$ and LoST* uses $b=128$. The language models use $N=8$ layer groups. The default commonsense configuration uses a learning rate of $1.5\times10^{-4}$ on \mbox{LLaMA-13B} and $10^{-4}$ on LLaMA-7B, LLaMA2-7B, and LLaMA3-8B. We train for two epochs with an effective batch size of 16 and a microbatch size of 2. Training examples are truncated to 256 tokens, with dropout 0.05 and loss on the response tokens. For arithmetic reasoning we train for three epochs with the same batch sizes. The learning rates are $8\times10^{-4}$ for LoST and $1.2\times10^{-3}$ for LoST*.

For the code generation configuration (0.75\% trainable parameters), we set $b=128$ and $N=8$. We adapt all four attention projections and the gate, up, and down projections in the feed-forward network. We train for one epoch at a learning rate of $2\times10^{-4}$, with an effective batch of 4 and a per-device microbatch of 1.

\paragraph{Image Classifiers.}
We adapt the attention and MLP projections of the 12-layer vision transformer and train the classification head. The sliding pattern changes every six layers. The default configuration uses $b=64$ and a learning rate of $10^{-3}$. LoST* uses $b=128$ and a learning rate of $8\times10^{-4}$. Following the training durations of \cite{fan2025make}, we use 35 epochs for Stanford Cars, 76 for DTD, 12 for EuroSAT, 11 for GTSRB, 15 for RESISC45, and 4 for SVHN.

\paragraph{NLU Encoders.}
RoBERTa-large and DeBERTa-v3-base use $b=64$, $N=3$, and an effective batch size of 32. Table~\ref{tab:nlu-hyperparameters} gives the task-specific learning rate and number of epochs. We apply dropout of 0.05.
\begin{table}[t]
\centering
\small
\begin{tabular}{lrrrr}
\toprule
& \multicolumn{2}{c}{RoBERTa-large} & \multicolumn{2}{c}{DeBERTa-v3-base}\\
\cmidrule(lr){2-3}\cmidrule(lr){4-5}
Task & LR & Epochs & LR & Epochs\\
\midrule
SST-2 & 2 & 24 & 7 & 20\\
CoLA  & 5 & 20 & 5 & 20\\
QQP   & 3 & 20 & 7 & 10\\
RTE   & 8 & 20 & 8 & 50\\
\bottomrule
\end{tabular}
\caption{Learning rates (in units of $10^{-4}$) and training epochs on GLUE.}
\label{tab:nlu-hyperparameters}
\end{table}

\ifstandalonesupplement\else
\input{sections/psm-task-results}
\fi
\paragraph{Baseline Configurations.}
For baseline training runs, we use the settings recommended by the original papers or implementations for the corresponding backbone and task. Where no matching setting is available, we use validation performance to choose the learning rate, batch size, and number of epochs. For commonsense reasoning, we use the rank-16 LoFT results of \cite{tastan2026loft}. The trainable entries in its query, key, value, up, and down projections total 28,049,408 on each 7B backbone and 28,311,552 on LLaMA3-8B. Dividing by the respective backbone parameter counts gives 0.42\% and 0.35\%. For the same reasoning tasks, we use the published FP16 DiaBlo configuration with 64 blocks~\cite{gurses2026diablo}. For code and vision we use the LLaMA2-7B and CLIP ViT-B/32 DiaBlo results of \cite{guan2026breaking}, including EuroSAT in the six-task average.

\paragraph{Training Efficiency.}
The LLaMA3-8B efficiency comparison uses one RTX 3090, FP16 mixed precision, an effective batch size of 16 and a microbatch size of 2 on Commonsense-170K. The memory column reports peak GPU memory, and training time measures the full fine-tuning run. The FLOPs column records cumulative training computation. LoST trains for two epochs, while LoRA, DoRA, and SpaRTA each train for three epochs.

%% file: sections/psm-task-results.tex
\begin{table*}[t]
  \centering
  \small
  \setlength{\tabcolsep}{4pt}
  \begin{tabular}{@{}lrrrrrrrrrr@{}}
    \toprule
    Variant & Param. (\%) & BoolQ & PIQA & SIQA & HellaS. & WinoG. & ARC-e & ARC-c & OBQA & Avg. \\
    \midrule
    LoST (w/o PSM)      & 0.44 & 76.1 & 90.5 & 83.4 & 95.5 & 89.8 & 93.4 & 83.5 & 90.2 & 87.80 \\
    LoST (sliding only) & 0.44 & 76.5 & 90.8 & 83.0 & 95.2 & 90.8 & 94.1 & 84.5 & 90.2 & 88.14 \\
    LoST (w/ full PSM)  & 0.45 & 76.9 & 90.8 & 83.3 & 96.0 & 89.3 & 94.1 & 84.2 & 91.6 & 88.28 \\
    \bottomrule
  \end{tabular}
  \caption{Effect of sliding and boundary handling on LLaMA3-8B at $b=128$.
  Task scores and their average are accuracies (\%).}
  \label{tab:psm-clipped}
\end{table*}

%% file: sections/cr-additional.tex
\subsection{Commonsense Reasoning on Additional LLaMA Backbones}
Tables~\ref{tab7} and~\ref{tab:commonsense13b} report eight-task results on LLaMA-7B, LLaMA2-7B, and LLaMA-13B. On LLaMA2-7B, LoST achieves 83.9\% accuracy with a trainable-parameter ratio of 1.06\%, compared with 83.4\% at 4.91\% for SMT. On LLaMA-13B, LoST achieves 85.2\% average accuracy, compared with 85.0\% for FFT.

%% file: sections/coverage.tex
\subsection{Output-Neighborhood Coverage}
We compare the intra-layer sparse patterns under the same parameter budget.
Each mask defines a bipartite graph between input and output dimensions.
For a contiguous input sub-vector $S_i$ of width $b$, let $\mathcal{N}(S_i)$
denote the set of output dimensions connected to at least one input in $S_i$.
The output-neighborhood coverage is
$\mathrm{NC}(S_i)=|\mathcal{N}(S_i)|/d_{\mathrm{out}}$.
Table~\ref{tab:rsp-neighborhood} reports the average and minimum coverage
over the input sub-vectors. With a $4096\times4096$ mask and $b=128$,
all three patterns have 131,072 active entries. The diagonal-block pattern
places these entries in 128 dense $32\times32$ diagonal blocks.
RSP connects every input sub-vector to all output dimensions, whereas
random and diagonal-block sparsity leave some outputs uncovered.

%% file: sections/coverage-table.tex
\begin{table}[t]
  \centering
  \small
  \setlength{\tabcolsep}{3pt}
  \begin{tabular}{@{}lrrr@{}}
    \toprule
    Pattern & $\mathrm{NC}_{\mathrm{avg}}$ & $\mathrm{NC}_{\min}$ & Avg. acc. (\%) \\
    \midrule
    Random sparse         & 0.6332 & 0.6177 & 87.3 \\
    Diagonal-block sparse & 0.0313 & 0.0313 & 87.0 \\
    RSP & \textbf{1.0000} & \textbf{1.0000} & \textbf{87.8} \\
    \bottomrule
  \end{tabular}
  \caption{Output-neighborhood coverage of three sparse patterns at a matched
  mask budget and average accuracy on the eight LLaMA3-8B commonsense
  reasoning tasks. Random-mask coverage is averaged over 20 masks.}
  \label{tab:rsp-neighborhood}
\end{table}

%% file: sections/nlu-results.tex
\newpage
\subsection{Natural Language Understanding}
\begin{table}[t]

\centering
\small
\setlength{\tabcolsep}{2pt}
\begin{tabular}{c c c c c c c}
\toprule
\textbf{Model} & \textbf{Method} & \textbf{SST-2} & \textbf{CoLA}	& \textbf{QQP} & \textbf{RTE} & \textbf{Avg.} \\
\midrule
\multirow{4}{*}[-1ex]{RoBERTa-large}
& FFT & \textbf{96.4} & 68.0	& \textbf{92.2}	& 86.6	& 85.8 \\
\addlinespace[1pt]
\cdashline{2-7}
\addlinespace[3pt]
& LoRA & 96.2 & 68.2 & 91.6 & 87.4 & 85.9 \\
& SpaRTA & 96.3	& 68.5	& 91.8 	& 86.3	& 85.7 \\
& \textbf{LoST} & \textbf{96.4}	& \textbf{69.2}	& 92.0 	& \textbf{88.1}	& \textbf{86.4} \\
\midrule
\multirow{4}{*}[-1ex]{DeBERTa-v3-base}
& FFT & 95.6	& 69.2	& \textbf{92.4}	& 83.8	& 85.3 \\
\addlinespace[1pt]
\cdashline{2-7}
\addlinespace[3pt]
& LoRA & 93.7	& 66.4	& 90.7 	& \textbf{85.9}	& 84.2 \\
& SpaRTA & 95.5	& 71.1	& 91.7 	& 84.7	& 85.8 \\
& \textbf{LoST} & \textbf{96.1}	& \textbf{72.1}	& 92.3 	& 85.6	& \textbf{86.5} \\
\bottomrule
\end{tabular}
\caption{Comparison among various fine-tuning methods for RoBERTa-large and DeBERTa-v3-base on four GLUE tasks.}
\label{tab5}

\end{table}

To assess architectural versatility, we evaluate LoST on the GLUE benchmark using RoBERTa-large \cite{liu2019roberta} and DeBERTa-v3-base \cite{he2021debertav3}. Table~\ref{tab5} shows LoST consistently yields the highest average performance. It reaches an average score of 86.4\% on RoBERTa-large, surpassing the 85.8\% FFT baseline. On DeBERTa-v3-base, LoST achieves 86.5\%, outperforming LoRA at 84.2\% and SpaRTA at 85.8\%. These consistent improvements indicate that the advantages provided by RSP and PSM are architecture-agnostic and effectively enhance natural language understanding performance across \mbox{diverse encoder backbones}.